# Litchi: A Multiscale Agentic Simulator for Physical AI

**Litchi AI Team**

Series: **Core** · **Forge** · **Agora** · **Pangea**

*“What I cannot create, I do not understand.”*
— Richard P. Feynman

Wanqi Zhong, Tianyu Xin, Jiankun Zhong, Haoran Liao, Heyang Yu, Haomin Li, Mingkang Zhang, Xiaobiao Du, Jie Tan, Yiming Wang, Haotian Shen, Bo Peng, Zizhuo Wang, Weitao Xiong, Kexu Li, Zhenyi Yang, Zhenyu Yang, Jiakang Jin, Chi Wan, Liyi Luo, Yongliang Shi, Haoxi Ran, Xiaoyu Tian, Haozhe Lou, Yiming Li

litchi-ai.com/world  github.com/Litchi-AI

**Abstract** Simulation is to physical AI what a coding environment is to software agents: the place where ideas are run, checked, and improved. Simulators for embodied AI have gone through three generations—hand-crafted physics engines, GPU-parallel and photorealistic platforms, and data-grounded or generative simulation—and we argue a fourth has begun. In an *agentic simulator*, coding agents build the world, add physics, calibrate it against measurements, and develop policies, all recorded so that it can be checked by people and on hardware. The physics a task needs is set by the *scale at which the robot interacts* with the world and the *frequency at which it must decide*. Crossing a city, a robot interacts over kilometers and decides a few times per second; peeling a fruit, it interacts through sub-millimeter contact and must react within a millisecond. Litchi is built along these two axes: each simulator covers one band of interaction scale and decision frequency. **Litchi-Pangea** provides open indoor–outdoor worlds for long-horizon spatial reasoning, navigation, and memory; **Litchi-Agora** provides interactive environments for mobile manipulation across built environments such as shopping malls; **Litchi-Forge** provides workcells for tool use and for complex materials and shapes. They loosely mirror the System 2/1/0 hierarchy and run on **LitchiCore**, a task-oriented engine and harness built with Warp. In **LitchiCore**, humans and agents co-build the physics solver: human experts supply the physical sensing that agents lack, and coding agents turn it into reusable solver components. Every component passes human verification, which checks the physics at the decision level; real-world tests, the stricter control-level standard, are harder to scale and so far cover a first set of tasks. Over 75 tasks, the share requiring a new solver fell from 68% to 24%, and in these first real-world tests policies developed in simulation succeeded in 30/30, 19/20, and 8/10 held-out trials. Looking ahead, agentic simulators will grow with every human interaction—mastering ever richer real-world materials and tasks, acquiring a sharper physical intuition from human feedback, and closing the Real2Sim2Real loop at a fraction of today’s real-world cost.

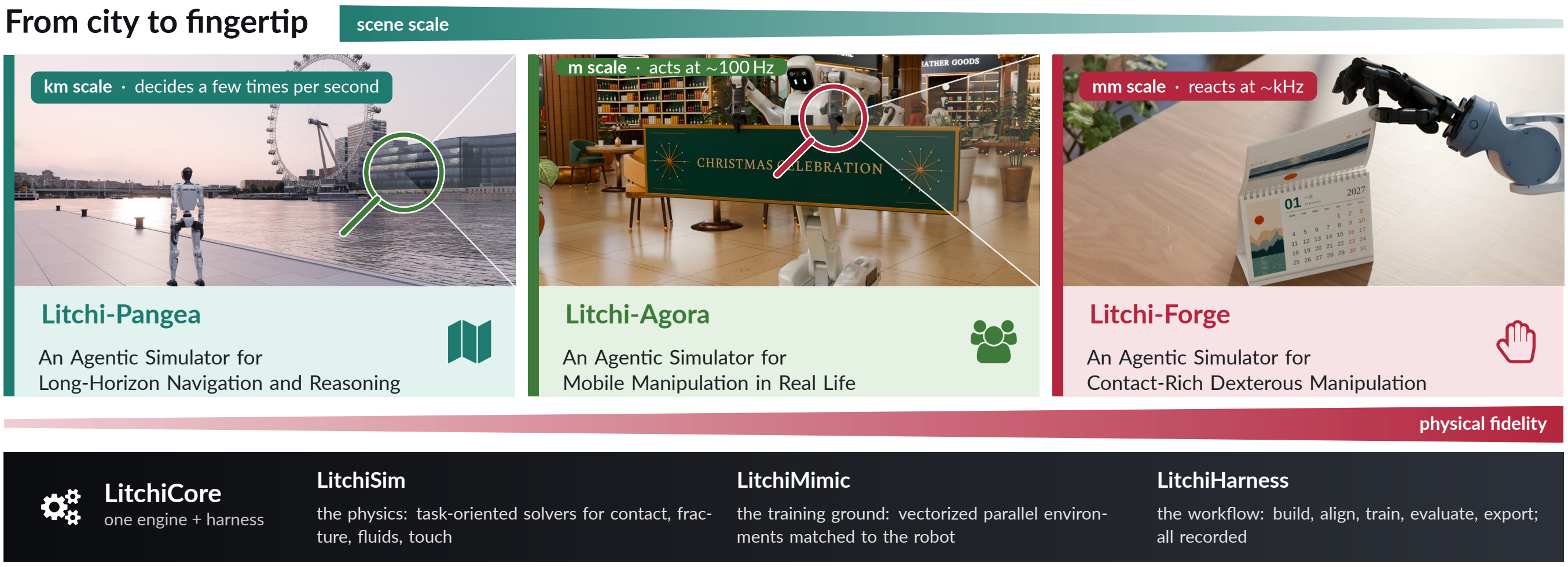

## 1 Introduction: why a fourth generation

Every leap in robot learning has followed a change in what simulators could provide. Fast rigid-body engines made model-based control practical [1, 2]. GPU-parallel simulation made reinforcement learning a routine route to legged locomotion and in-hand dexterity [3–6]. Photorealistic platforms turned navigation and rearrangement into benchmarks [7–9]. Generative models and real-to-sim reconstruction then began to synthesize scenes from data instead of building them by hand [10–13].

Recent foundation models have made simulation construction increasingly agentic. Coding agents write reward functions [14], reconstruct scenes and write teacher controllers in them [15], grow robot toolboxes through open-ended exploration in simulation [16], run real-robot improvement loops [17], build physics-ready twins from a single video [18], generate articulated assets by the hundred thousand [19], write missing physics into an engine [20, 21], and revise their own policies at execution time [22]. Software engineering went through the same transition: agents became productive once they had executable environments with tests [23, 24]. Shi's “Sim2Real 1.0→4.0” framing describes the same shift from the control side [25]. Computation moves from online optimization at deployment, to offline RL in training, and now to agent reasoning during development, which is then amortized into a fast policy.

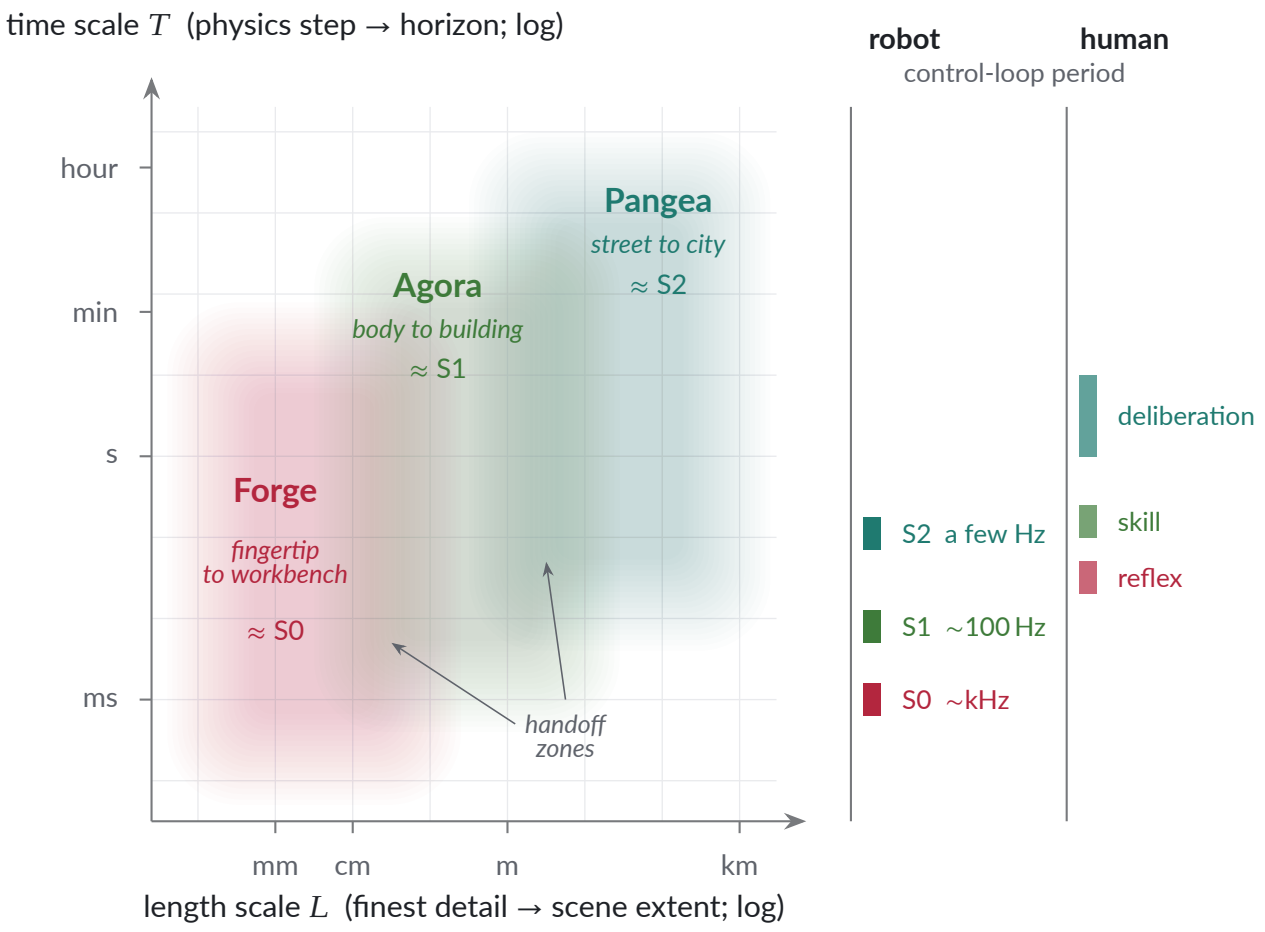

**Figure 1. One map for three simulators.** A schematic on logarithmic axes. Each region runs from the finest detail a level resolves to the extent of its scenes ($L$), and from its physics step to its task horizon ($T$). Each level spans a few orders of magnitude, like one camera at three magnifications. Edges are soft because the ranges shift with the task. Overlaps are *handoff zones* where an object passes from one level's model to the next. *Right:* order-of-magnitude control-loop periods for System 2/1/0 in current humanoids [26–28] and their loose analogues in people [29, 30].

**Two gaps.** Current agentic simulators face two limitations. (*a*) *The first is a ceiling imposed by the physics solver.* Agents readily write rewards, tasks, scenes, and assets, but they can only reach the physics already in the solver. A new mechanism—anisotropic tearing, slip-dependent friction, strain-rate stiffening—cannot be inferred from code alone. A coding agent lacks the senses and embodied intuition to judge it. Raising this ceiling requires human-in-the-loop sensing and deployment feedback—a physical analogue of RLHF—not more agent compute. (*b*) *The second is that simulators do not match real life.* Existing platforms are narrow slices—city-scale navigation, tabletop manipulation, or one workcell's contact regime—each tailored to a single scale, a single family of physics, and a small set of embodiments and tasks. Real life is a continuum. On a single errand, a robot may cross a city, enter a shop, carry a basket through the aisles, and peel a piece of fruit. Scene scale, time scale, and physics change along the way. No current simulator covers that continuum, or is rich enough in materials, humans, and tasks to stand in for it. *Hence, current simulators are neither physically deep enough nor broad enough to serve as a virtual playground for training or deploying robots in real life.*

**Our thesis.** Litchi addresses these limitations with two coupled contributions: an infrastructure that raises the ceiling of physics simulation, and an agentic multiscale layer that turns that physics into worlds that match real life. **LitchiCore** is an infrastructure stack built on Warp and compatible with Newton: an open, task-oriented engine, an extensible solver library, and a versioned harness. Its development is guided by human observation and physical experiment. While coding agents can extend the simulator, judging whether a simulation faithfully captures real-world behavior requires grounding in physical observations and hardware trials. Operators and domain experts identify the behaviors that existing solvers fail to capture—a peel that tears more easily along its fibers than across them, localized slip that precedes the loss of a grasp, a soft material that stiffens at higher shear rates—and coding agents translate these observations into constitutive models: anisotropic cohesive laws, slip-dependent friction, rate-dependent stiffness. Each is implemented as a reusable solver component. It joins the shared library once it passes human verification—the simulation reproduces the demonstration and agrees with physical sensing—and becomes available to later tasks and embodiments. Real-world tests are the stricter standard; they are slower to scale, and we are extending them from a first set of tasks to the whole library. **The multiscale layer** is its complement. Ideally, a single simulator would resolve everything everywhere: a whole city, simulated down to fingertip contact. In practice, compute is finite, and the cost of physics grows steeply with both the extent of a scene and the detail at which it is resolved. A world that is city-sized and contact-accurate at once is out of reach today, and most of that fidelity would be wasted: a robot crossing a street does not need the fracture mechanics of every fruit in the market. Litchi therefore allocates physics by level, and lets coding agents assemble each world at the scale its task demands, as shown in Fig. 1. Together the two form one ecosystem: LitchiCore makes physics faithful; the multiscale layer makes the simulator diverse and fit for real life. Our contributions:

- **Infrastructure that raises the ceiling:** LitchiCore, its engine, solver library, and versioned harness, together with a human-in-the-loop process that distills human sensory feedback into simulation models.
- **An agentic multiscale platform:** **Litchi-Forge**, **Litchi-Agora**, and **Litchi-Pangea**, three simulators, built with the help of coding agents, that share one core and cover the diversity of real life from city scale to workcell scale.

## 2 Four generations of simulation

Fig. 2 summarizes the four generations. We draw the boundaries by the role the simulator plays, not by date.

**Gen I: hand-authored engines.** ODE, Gazebo, MuJoCo, Bullet, DART, and Drake [1, 2, 31–34] gave roboticists reliable articulated-body dynamics with contact. Experts

| | **Gen I** c. 2000–2016<br>**Hand-authored engines** | **Gen II** 2017–2024<br>**Parallel & photoreal simulators** | **Gen III** 2022–2025<br>**Data-grounded & generative** | **Gen IV** 2024 –<br>**Agentic simulators** |
| --- | --- | --- | --- | --- |
| **Simulator as** | **a model to control** | **a gym for learning** | **a data engine** | **a workspace for agents** |
| | **’01** ODE<br>**’04** Gazebo<br>**’12** MuJoCo<br>**’16** PyBullet<br>**’12** DART<br>**’14** Drake<br>*CPU, one world at a time; models written by experts* | **’17** AI2-THOR<br>**’17** CARLA<br>**’19** Habitat<br>**’20** SAPIEN<br>**’21** Isaac Gym<br>**’21** Brax<br>**’22** BEHAVIOR<br>**’24** Isaac Lab | **’23** Infinigen<br>**’24** RialTo<br>**’24** RoboGen<br>**’24** Holodeck<br>**’24** V-IRL<br>**’24** UniSim<br>**’25** Cosmos<br>**’25** ASAP | **’24** Eureka†<br>**’26** ENPIRE<br>**’26** SimEX<br>**’26** Cléo<br>**’26** Newton 1.0<br>**’26 Litchi**<br>*†precursor: an LLM writes the reward* |
| **Who builds the world** | Experts hand-write dynamics and models | Engineers write GPU kernels; scanned & curated assets | Real-world captures and generative models | **Coding agents**, checked against physical measurements |
| **Where the compute goes** | Online optimization at deployment (e.g. NMPC) | Offline RL across $10^3$–$10^5$ parallel worlds | Offline RL + correction from real-robot data | Agent reasoning at dev time, **amortized** into fast policies |
| **What transfers to the robot** | Reduced-order model + controller | Neural policy (domain-randomized) | Calibrated policy, reconstructed scenes | Policies **and** solvers, tools, versioned evidence |
| **Sim2Real analogue** | **Sim2Real 1.0** | **Sim2Real 2.0** | **Sim2Real 3.0** | **Sim2Real 4.0** |
| **Open limitation** | Slow, small scenes; no learning at scale | Fixed physics; large scenes *or* rich contact, rarely both | Looks real, but physics is seldom verifiable | Capped physics, narrow scope; → **Litchi: city to fingertip** |

**Figure 2. Four generations of simulation for embodied AI.** Each era changed *what a simulator is for*, *who builds the simulated world*, and *what crosses the reality gap*. Eras overlap in time; systems are placed by paradigm and first public release or major publication. The Sim2Real row follows [25]. Systems: ODE [31], Gazebo [2], MuJoCo [1], PyBullet [32], DART [33], Drake [34]; AI2-THOR [8], CARLA [35], Habitat [7], SAPIEN [36], Isaac Gym [3], Brax [37], BEHAVIOR-1K [9], Isaac Lab [38]; Infinigen [10], RialTo [12], RoboGen [39], Holodeck [11], V-IRL [40], UniSim [41], Cosmos [13], ASAP [42]; Eureka [14], ENPIRE [17], SimEX [16], Cléo [15], Newton [43].

wrote the models, and the simulator was a *model to control*, typically one CPU world at a time.

**Gen II: parallel and photoreal platforms.** GPU-parallel engines [3, 37, 38, 44–47] run thousands of worlds per GPU. Embodied-AI platforms [7–9, 35, 48–50] built on scanned interiors [51], and game worlds became training grounds for generalist agents [52]. The simulator became a *gym for learning*. Domain randomization and teacher–student adaptation [53–56] carried policies across the reality gap. Two limits remained: physics was fixed by the engine developers, and a platform usually offered large scenes or rich contact, but not both.

**Gen III: data-grounded and generative.** Real data began to shape the simulator. Real-to-sim pipelines recover geometry and articulation [12, 57], and metric, geometrically grounded reconstructions make closed-loop navigation testing trustworthy [58, 59]. System identification and learned residuals correct dynamics [42, 60, 61]. Procedural and LLM-driven generators synthesize scenes and tasks [10, 11, 39, 62–64]. World models and world-action models learn to predict observations, and increasingly physical state, directly [13, 41, 65, 66]. The simulator became a *data engine*. Its output looks increasingly real, but its physics is seldom verifiable.

**Gen IV: agentic simulators.** The simulator becomes a *workspace for agents*. Eureka was a precursor, editing only the reward [14]. ENPIRE gives coding agents a harness for real-robot reset–execute–verify loops [17]. SimEX uses a rough simulator as a laboratory in which agents grow a code toolbox and adapt the toolbox and simulator from a few real trials (26/30 real successes vs. $\leq$3/30 for baselines) [16]. Cléo reconstructs the scene, writes privileged teachers, and distills them into a 45 ms student policy [15]. In each case, what crosses the reality gap now includes *tools, solvers, and knowledge*. That is why a “roughly right” simulator can still be useful, as long as reality stays in the loop [25]. These examples still leave two gaps: the physics models themselves are rarely edited, and few systems report how closely simulation and reality agree. Sec. 2.1 surveys the fast-growing family of agentic-simulation work that has appeared since.

## 2.1 The 2026 landscape: where the agent acts

The literature of the last two years can be read along the seats of the loop: what is built, what evidence from the real world is used, what check judges progress, and who improves the loop [69, 70]. We group representative work by the object the agent edits.

**Building worlds, tasks, and assets.** Agents write rewards, tasks, curricula, and terrain [14, 39, 71–74]. They generate articulated assets at scale: Articulate-Anything turns a phone video into a jointed URDF [75], and RFW-A has agents author category-level procedural generators that amortize the API cost from $1.24 per asset to about $0.05, producing over 400K sim-ready articulated assets in more than 500 categories [19]. From a single video, SimFoundry builds a physics-ready twin whose scores rank policies close to the robot [18]; TwinScaler fits mass and friction by replaying existing demonstrations [76]; Real2Worlds2Real keeps verified building procedures as reusable skills [77]; ARSTAG turns a single image and instruction into training data [78].

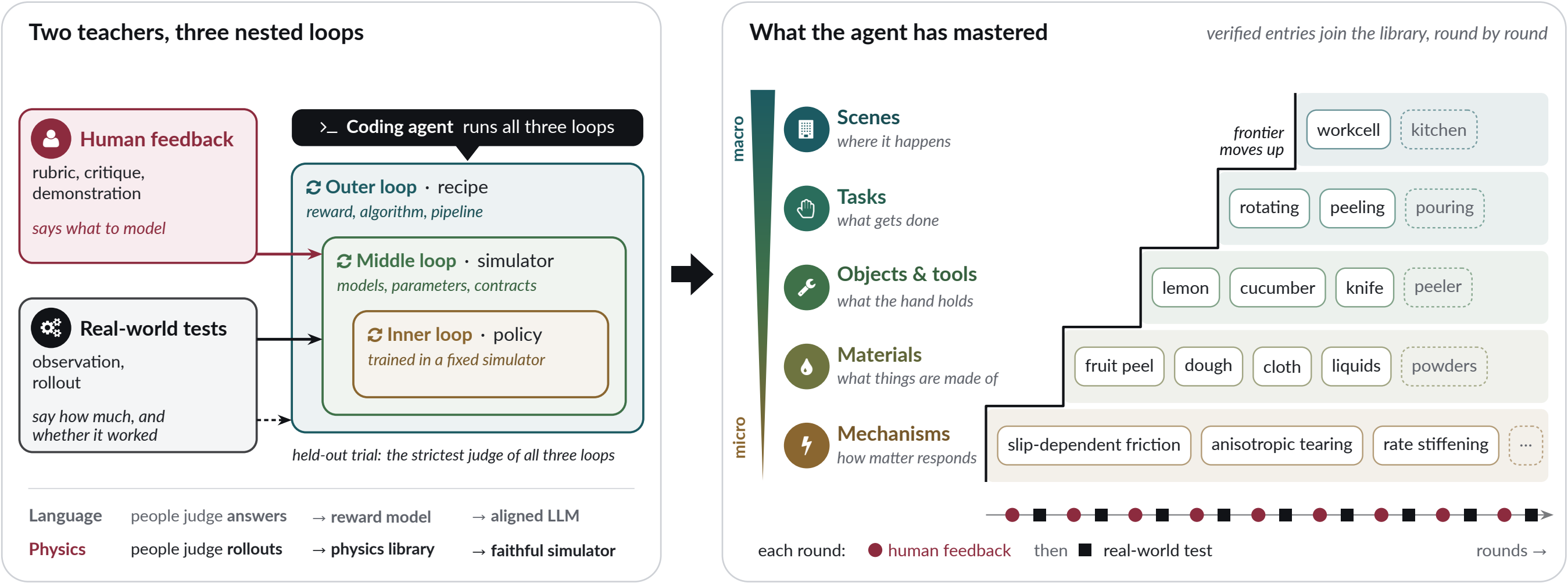

**Figure 3. Human feedback and real-world tests grow what the agent has mastered.** *Left:* the agent searches in three nested loops. The inner loop improves a policy in a fixed simulator, the middle loop improves the simulator, and the outer loop improves the recipe. Two teachers act on the middle loop. People give rubrics, critiques, and demonstrations, which tell the agent *what* to model; real-world observations tell it *how much*. Every solver must pass human verification (decision level); held-out hardware rollouts, the stricter real-world test (control level), judge the result of all three loops on the tasks where they have been run. *Bottom left:* the analogy to RLHF [67, 68]: what human preferences do for a language model, human physical judgment does for a simulator (Sec. 3.1). *Right:* a schematic of the result. Every round adds verified entries, and each level is composed from the one below, so mastery spreads from micro (mechanisms) to macro (scenes). Entries are examples; dashed ones stand for what comes next.

**Fitting and editing the simulator.** Robot logs move the simulator: PACE identifies a legged robot's joints from a 20 s chirp [79], Contact-UAN corrects a humanoid's actuator model from 6.5 min of walking [80], ASAP learns a residual action [42], LoopSR closes the loop 30 times on a quadruped [81], and BumbleBee twice on a humanoid [82]. Neural surrogates replace solvers: NeRD puts a transformer in the solver's place [83], SuperMimic differentiates a learned copy of the simulator step [84], HumanoidNDM fits dynamics from a real robot's logs [85], and PaletteSim interpolates between four engines using a latent fitted to real clips [86]. Editing the engine itself is newest: EMPIRIC has an agent write a missing mechanism as code and choose experiments to fit it [20]; RoboBuilder lets an agent edit its simulator after a filmed real failure, behind a gate that requires the old design to fail as filmed [21].

**Running, closing, and recursing.** Agents now run the simulation half of the robot-RL pipeline through executable gates (HARBOR) [87], and the real half through agent-written reset and verification (ENPIRE) [17]; SimEX adapts both its toolbox and simulator from a handful of real trials [16]; Cléo reconstructs, writes teachers, and distills a 45 ms policy [15]; F4R turns each real failure into targeted simulated practice [88]. Beyond one lap, CoDA lets the scene generator co-evolve with the policy through a memory of diagnosed failures [89]; VLAW refines a video world model on real rollouts [90]; and a 123-round agentic run showed both the promise and the danger: agents acquired a missing active-viewing capability, yet optimized what the evaluator measured, errors included, and never solved the target task [91]. Evaluation is the weak link: SIMPLER, SimFoundry, and TwinScaler show that a good simulator can rank policies like the robot (Pearson $r \approx 0.9$) [18, 76, 92], while most agentic papers report only task success in their own simulator.

**What remains unclaimed.** Across this landscape the agent almost always edits the *content* of a simulation—a task, an asset, a scene, a parameter—and only rarely the physics. Work concentrates at tabletop scale. No system yet carries one agent-built, physics-grounded simulator across city, room, and workcell. Litchi aims at that gap.

## 3 What makes a simulator agentic

We call a simulator *agentic* when four of its parts are explicit, editable by agents, and verifiable, and when two signals from outside the simulation steer every edit: human feedback and real-world tests (Fig. 3). Fig. 4 shows how Litchi realizes this definition.

**(i) A task contract.** A contract fixes the admissible initial conditions, sensor channels, commands, reward, and termination conditions. The policy interface is identical in simulation and on hardware [93]:

$$h_t = \Phi(o_{0:t}, u_{0:t-1}), \quad a_t \sim \pi(\cdot \mid h_t), \quad u_t = G(a_t, u_{t-1}). \tag{1}$$

Learned policies, code policies [94], and agent-written controllers can therefore be swapped in without changing anything else.

**(ii) An extensible model library.** Contact laws, fracture criteria, sensor models, and human behavior models are

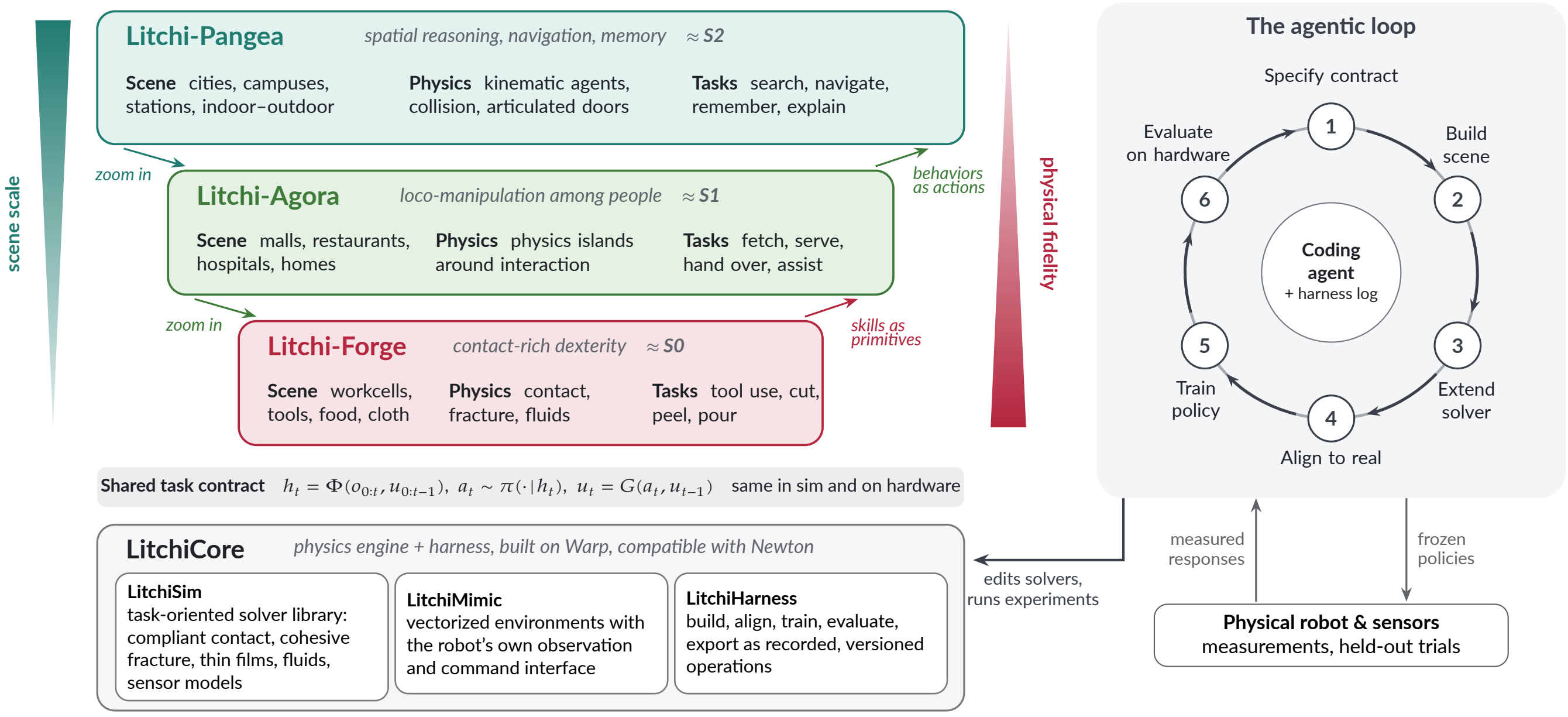

**Figure 4. The Litchi architecture.** *Left:* three simulators share one contract (Eq. (1)) and one core. From Pangea to Forge, scene scale shrinks and physical fidelity grows. Context zooms in (a city errand leads into a building, and the building into a workcell), and capabilities pass upward (Forge skills become primitives in Agora, and Agora behaviors become actions in Pangea), mirroring S2→S1→S0 calls. *Bottom:* **LitchiCore** provides the solver library, robot-matched vectorized environments, and the harness. *Right:* coding agents specify, build, extend, align (Eq. (2)), train, and evaluate on held-out hardware, and every step is logged.

code that agents may extend. A Gen II simulator exposes parameters; an agentic simulator also exposes the *model family*.

**(iii) Measurement-grounded alignment.** For an edited model block $\theta$, the simulator replays recorded commands and fits predicted readings $\hat{y}$ to measurements $y$:

$$\hat{\theta} \in \arg\min_{\theta \in \Theta} \tfrac{1}{2} \|\hat{y}(\theta) - y\|_W^2, \tag{2}$$

using gradients where the path from $\theta$ to $\hat{y}$ is differentiable and bounded search elsewhere. Parameters that the data do not constrain keep documented priors. Eq. (2) fits parameters *within* a model family. It cannot tell the agent that the family is missing a mechanism; that signal comes from people (Sec. 3.1).

**(iv) A harness with evidence.** Scene construction, alignment, training, evaluation, and export are recorded operations with versioned inputs and results. Human feedback is recorded in the same way, attached to the edit it prompted. The harness separates what an agent *may* edit from what it *may not*. Recorded human feedback, the measurements behind the residual in Eq. (2), and held-out hardware trials are fixed. An agent allowed to rewrite its exam will pass it [17].

### 3.1 Humans in the loop: a physical analogue of RLHF

**Why people are needed.** A residual in Eq. (2) says that simulation and measurement disagree. It does not say why. A coding agent reads code, logs, and pixels, but it has never held a lemon as it begins to slip, or felt a peel give way along its fibers. People carry that intuition from a lifetime of contact, and can often tell what is wrong after watching a single rollout. Language models once faced the same problem: no formula says what makes an answer helpful. RLHF solved it by asking people to compare outputs, fitting a reward model to their preferences, and optimizing the policy against that model [67, 68]. Physical plausibility is similar: easy for a person to judge, hard to write down.

**Three kinds of feedback.** Human feedback enters the loop in three forms. A *rubric* goes beyond an RLHF preference, which picks among given options: it first defines the options and how they relate to one another, and then grades simulated rollouts against the real recording. A *critique* says in words what is wrong: the peel should tear along its fibers and not across them, the lemon slipped before it dropped, the dough is too stiff when sheared quickly. A *demonstration* has an operator perform or teleoperate the task and report what they see and feel. The agent treats each as a hypothesis about the model family. It proposes a candidate mechanism, fits its parameters with Eq. (2), and shows the new rollout beside the real one for the next round.

**Two standards for a solver to pass.** We hold a solver component to two standards of different strength. The first is *human verification*. A person compares the simulated rollout with a recorded human demonstration and confirms that it reproduces what happens—which contacts form, where a material yields or tears, whether the cap turns or the fingers slip—and that it agrees with their physical sensing. This checks the simulator at the *decision level*: it is right *in kind* about the outcomes a policy chooses between, so the strategy that succeeds in simulation is the right strategy to try in reality. The second is the *real-world test*: a policy trained in simulation runs on the physical robot. This checks the simulator at the *control level*, where the forces, slip thresholds, and timing on which a closed loop depends must also be right *in amount*. The real-world test is the strictest standard, but it is also the hardest to scale: every trial needs hardware, resets, and an operator, whereas human verification takes minutes per mechanism. Today every component in the library has passed human verification. Real-world tests cover a first set of tasks (Sec. 6); they show the potential of the approach, and extending them is our next priority (Sec. 7).

**Feedback that compounds.** A reward model amortizes human preferences; the model library amortizes human intuition. An observation is given once, becomes a calibrated mechanism, passes human verification, and is then available to every later task. Mastery therefore grows from micro to macro (Fig. 3): mechanisms combine into materials, materials into objects and tools, objects into tasks, and tasks into scenes. As the lower levels fill in, people are asked less about constitutive laws and more about whole behaviors: whether a pour looks right, whether a crowd parts naturally. Sec. 6 gives early evidence of this compounding: over 75 tasks, the share that required a new solver fell from 68% to 24%.

**Three loops, three fixed checks.** Simulator development is then a nested search (Fig. 3, left) [69]. In the inner loop, a policy improves inside a fixed simulator. In the middle loop, the simulator improves: people propose what to model, Eq. (2) fits it, and contracts are revised. In the outer loop, the recipe (reward, algorithm, pipeline) improves. Four design choices distinguish the systems of Sec. 2.1: what the agent builds, which evidence it uses, what check tells it that it has improved, and which of these it may change [69]. The check is decisive: when the agent could edit the evaluator, a 123-round run optimized the evaluator's errors as faithfully as its intent [91]. Litchi therefore fixes three things the agent may not edit: the recorded human feedback, the measurements behind the residual in Eq. (2), and the held-out hardware trial. Human verification is the gate every solver passes today; the held-out real-world test is the stricter judge, and the one we are scaling.

## 4 Scales of space, time, and control

Which physics a task needs is decided by three scales. The first is the *length* $L$, which runs from the smallest detail that decides success to the extent of the scene. The second is the *time* $T$, which runs from the physics step needed to resolve that detail to the task horizon. The third is the *frequency* $f$ at which the controller must close its loop. These scales are coupled. A controller running at $f$ needs physics stepped several times faster than $f$ (a rule of thumb of 5–10×). Resolving smaller features needs finer spatial and temporal discretization. For a fixed compute budget, a simulator therefore trades extent for resolution. Litchi does not pick a single point on this trade-off. It places three simulators on it (Fig. 1), each covering a comparable dynamic range of a few orders of magnitude:

- **Pangea**: the scale of streets and cities, from meters to kilometers. Physics steps are coarse, horizons run from minutes to hours, and decisions are made a few times per second.
- **Agora**: the scale of bodies and buildings, from centimeters to tens of meters. Steps are on the order of milliseconds, horizons run from seconds to minutes, and visuomotor control closes on the order of a hundred times per second.
- **Forge**: the scale of fingertips and workbenches, from sub-millimeter detail to an arm's reach. Steps are sub-millisecond, horizons are seconds, and contact is closed at the kHz level.

| | In people | In robots | Litchi |
|---|---|---|---|
| **S2** | Slow, effortful reasoning [95]; seconds | VLM for scenes and language, 7–10 Hz [26, 28] | **Pangea** where to go |
| **S1** | Fast, automatic skill [95]; 100–250 ms | Visuomotor policy, 120–200 Hz [26, 28] | **Agora** how to move |
| **S0** | Spinal and long-latency reflexes; 20–100 ms [29, 30] | Balance, contact, whole-body control, 1 kHz [27] | **Forge** how to touch |

**Table 1. A loose analogy between the System 2/1/0 hierarchy and the Litchi levels.** Kahneman's theory has two systems; “System 0” is a robotics addition for the fastest layer.

These are orders of magnitude, not specifications. The boundaries are soft, neighboring levels overlap, and the exact range is set per task.

**A loose analogy to System 2/1/0.** The three levels line up with the control hierarchy that modern robots borrow from cognitive science (Table 1). Kahneman's System 2 is slow and effortful, and his System 1 is fast and automatic [95]. Humanoid stacks implement them as a vision–language model at 7–10 Hz and a visuomotor policy at 120–200 Hz [26, 28]. Helix 02 adds a 1 kHz “System 0” for balance, contact, and whole-body coordination [27]. People have a comparable bottom layer: spinal and long-latency reflexes that correct for perturbations within tens of milliseconds, together with the passive compliance of skin, tendon, and muscle [29, 30]. The analogy explains why the levels need different physics. A layer's mistakes show up at the scale it controls. S2 mistakes are semantic and spatial, so Pangea spends its budget on extent, appearance, and memory. S0 mistakes are mechanical, so Forge spends its budget on contact and materials. The correspondence is loose: each level still runs the full stack, and each is simply where one layer is most strongly tested.

## 5 Litchi: from fingertip to city

Litchi is built from the task down, and its tasks come from the real world. People have many kinds of needs, and those needs have produced many kinds of occupations: someone folds garments, someone fills dumplings, someone braids rope, someone sorts parts.

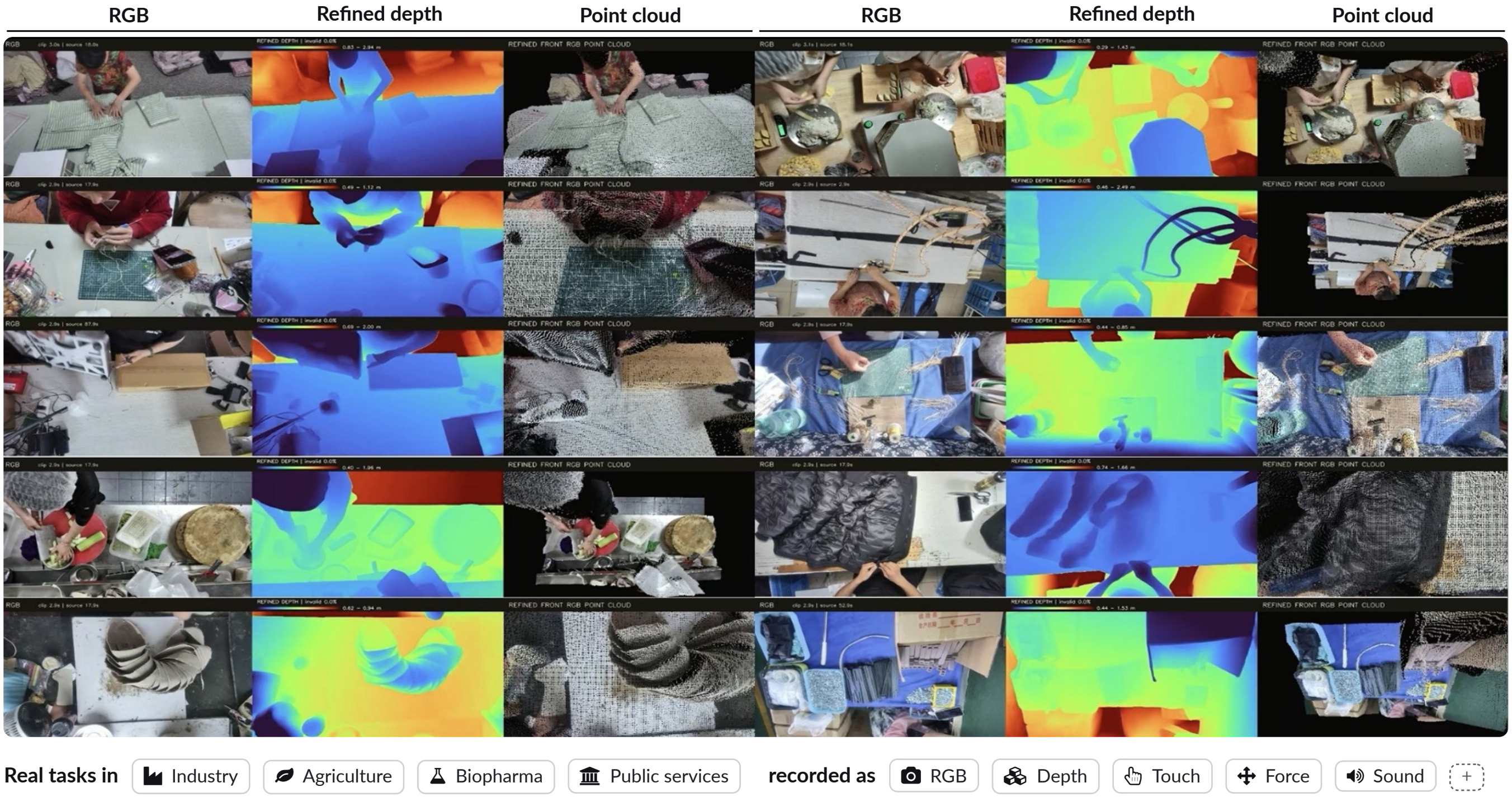

**Figure 5. Litchi starts from real tasks.** Ten tasks from our capture pipeline, each shown as RGB, refined depth, and the resulting colored point cloud. We record people at work in thousands of real scenes across industry, agriculture, biopharma, and public services, in several physical modalities: RGB, depth, touch, force, and sound, among others. The figure shows the visual ones. These recordings are the raw material from which Litchi’s tasks, scenes, and physics are built.

Each occupation is a set of tasks, carried out in a real place with real tools and materials. We take these scenes and tasks as our starting point. Our capture pipeline records people at work in thousands of real scenes across industry, agriculture, biopharmaceutical production, and public services (Fig. 5). It records the physical modalities that the work involves: RGB, depth, touch, force, and sound, among others.

These recordings are the raw material of Litchi. They show what tasks matter, what a scene contains, and how materials respond. Each task then states its own requirements: the physics it needs (Sec. 5.1) and the world it needs (the three simulators that follow). We describe the infrastructure from the bottom up: the shared core first, then the three levels.

## 5.1 LitchiCore: engine and harness

We begin at the bottom of the stack, because every simulator above it inherits its physics. **LitchiCore** [93] is built with Warp [96] and compatible with Newton [43]. It has three parts: *LitchiSim* supplies the physics, *LitchiMimic* the training environments, and *LitchiHarness* the record of how both were built.

**From the task to the mechanism.** LitchiSim starts from a real task and asks which kinds of matter are involved, and what acts on them (Fig. 6, top left). Modern physical simulation is Eulerian–Lagrangian. Fields such as force, heat, and pressure are defined over space, on an Eulerian grid. Matter is carried by Lagrangian particles and meshes that move through that space. At every step the field drives the matter, and the matter updates the field. LitchiSim takes this structure as its organizing principle (Fig. 6, top): a mechanism is the response of one kind of matter to one field.

**Anything that is a field can be simulated.** Force acting on a soft solid gives elasticity, yield, and fracture. Heat acting on the same solid gives conduction and, past a threshold, a change of phase. Pressure acting on a thin film gives drag. A magnetic field acting on a ferrous part gives attraction, and light acting on a surface gives the reflection and refraction that a camera reads. Mechanics, materials science, and thermodynamics are in this view not separate modules. They are regions of one table, with fields along one side and kinds of matter along the other. Any phenomenon that can be written as a field acting on matter enters the same way. It is implemented once as a solver component, calibrated against measurement with Eq. (2), and passes human verification. From then on it belongs to the library, not to the task that first needed it.

**A task is a composition.** The nine tasks in Fig. 6 are examples of what the library supports. Soldering is heat and force acting on a rod of solder that melts into a fluid. Hot–cold mixing is the same two fields acting on a fluid alone. Peeling a lychee and slitting a mailer both load a thin shell until it tears; shoveling snow loads a granular medium instead. Noodle dough and soft serve are both soft solids that yield, one pulled into strands and the other extruded through a nozzle.

**Why the infrastructure compounds.** Tasks are many; mechanisms are few. Since mechanisms recur, a new task is mostly a new combination of existing ones—only some-times a new one. Adding a mechanism upgrades every simulator in the series at once, and every later task too; a new field or kind of matter adds an entire row or column to the table. Litchi thus measures its infrastructure by the physics it has mastered, not the scenes it ships: across 75 tasks, the share needing a new solver fell from 68% to 24% (Sec. 6).

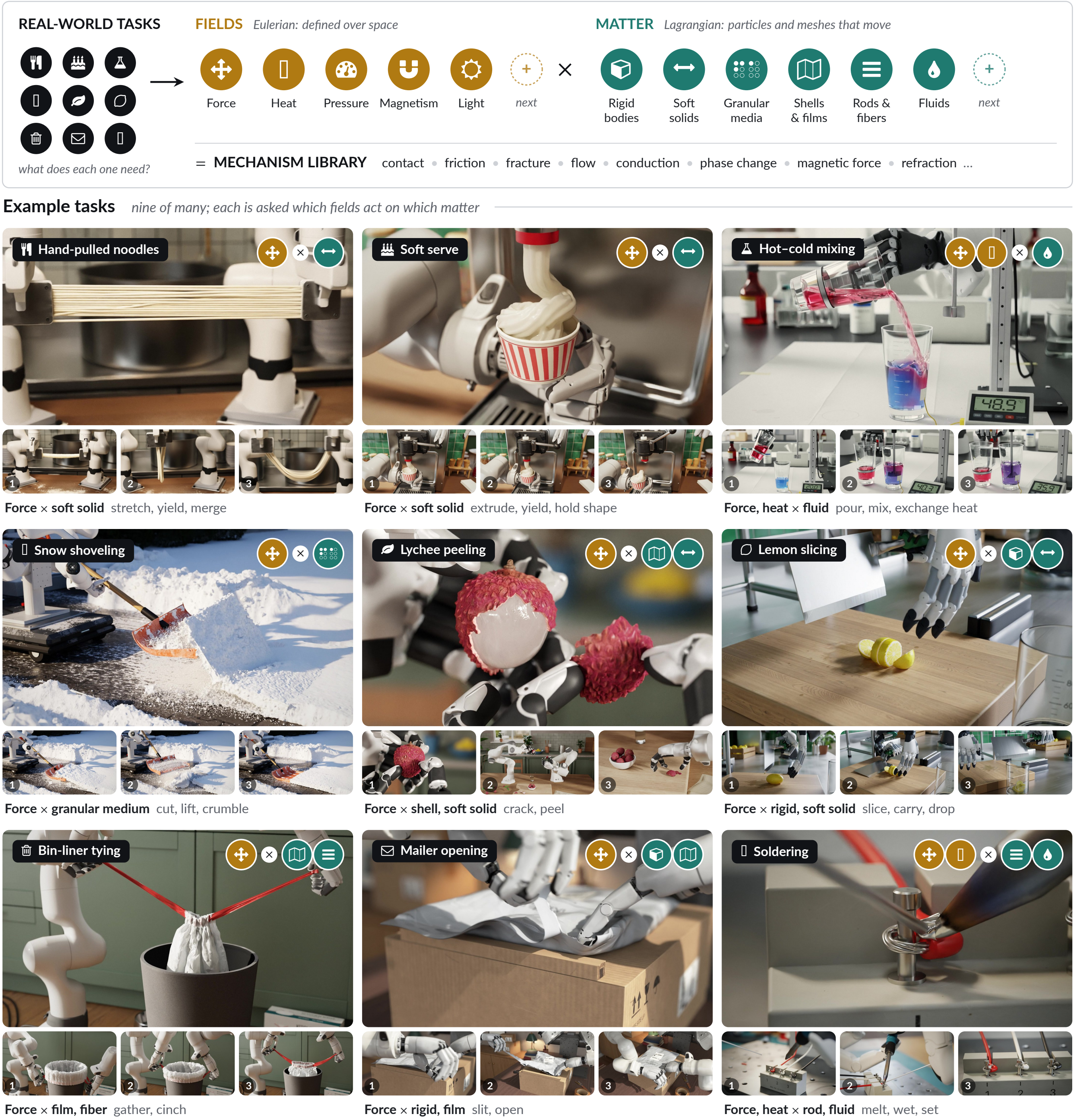

**Figure 6. From real-world tasks to reusable physical mechanisms.** *Top.* For each task, we identify the physical interactions that govern its outcome and the sensor feedback required for control. We characterize these interactions through the physical fields involved and the materials that respond to them. LitchiCore composes existing solvers to reproduce these interactions and extends its library when a new mechanism is required. Once implemented, a mechanism can be reused across tasks with different geometries, material properties, and control strategies. Dashed outlines indicate additional fields and materials that the library can accommodate. *Bottom.* Nine representative tasks simulated in LitchiCore. Each example highlights a key interaction and its temporal evolution over three successive frames. Matching icons connect each task to the physical fields and materials involved.

**LitchiMimic: the robot’s own interface.** LitchiMimic provides vectorized environments that use the robot’s exact observation and command conventions (Eq. (1)). Policies are trained with model-free or model-based reinforcement learning.

**LitchiHarness: from a video to a checked solver.** LitchiHarness logs every step. A task begins with a video of the physical demonstration; a coding agent identifies the bodies and mechanisms, then selects or extends solver components. The extension must first pass human verification—a reviewer confirms that the simulation reproduces the demonstrated motion and agrees with their physical sensing—before any policy is trained. Each step stores its inputs and results, so later tasks or human reviewers can trace why a mechanism was added and what evidence supports it.

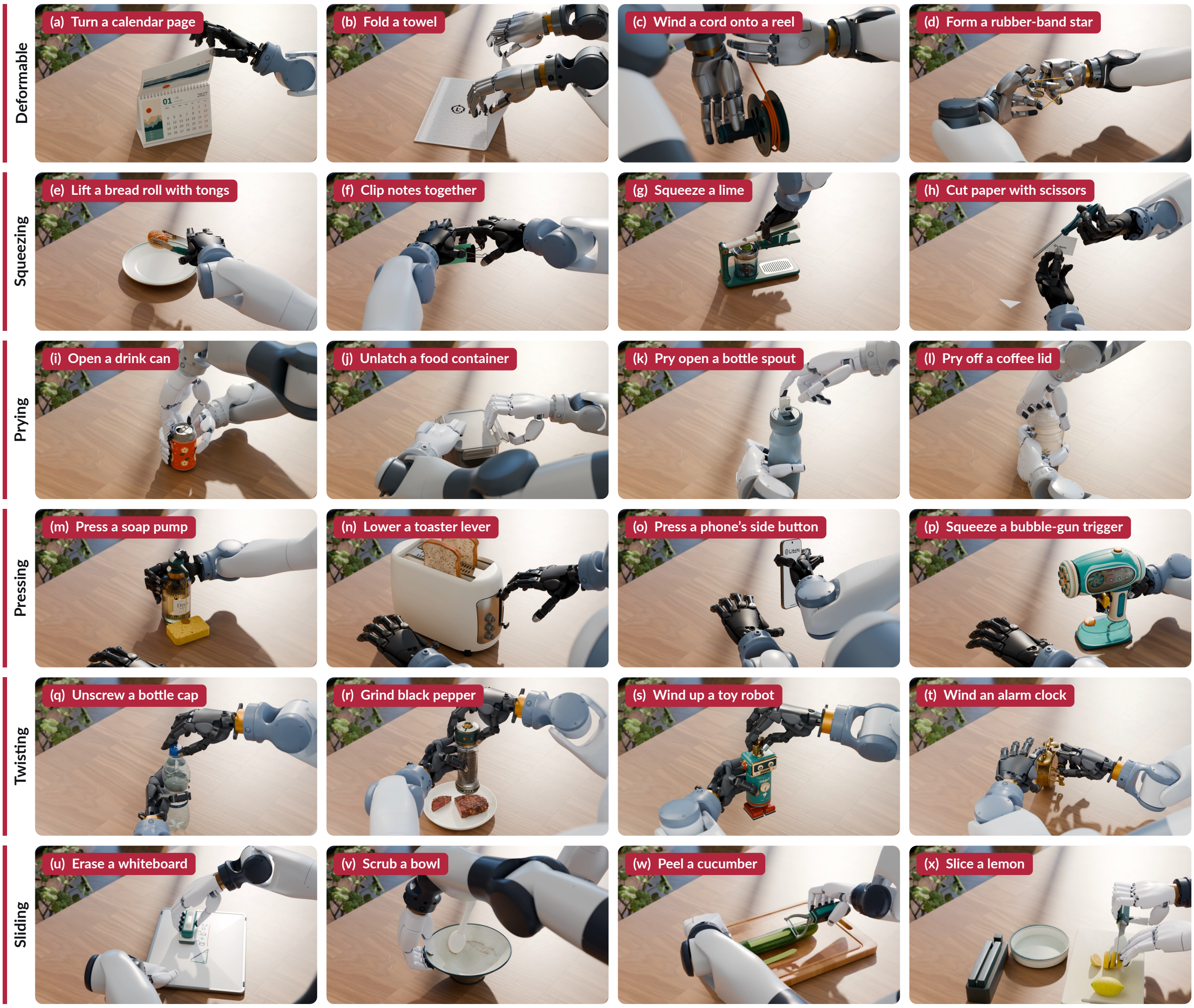

**Figure 7. Dexterous manipulation in Litchi-Forge.** Twenty-four dexterous tasks simulated in Forge, one still from each rollout and one row per contact family: deformable objects, opposed squeezing, prying and unlatching, pressing and triggering, twisting and winding, and compliant sliding. Every task begins from a recorded human demonstration, and its solver components passed human verification against that recording.

### 5.2 Litchi-Forge: where the hand meets the world

Forge focuses on dexterous manipulation at the scale of fingertip contact. Its fixed workcells organize 24 tasks into six contact families (Fig. 7), extending naturally to tool use such as knife cutting [97]. Each family stresses a distinct regime of physics: deformable objects (pages, cloth, cords, and elastic bands) under self-contact; opposed squeezing through tools such as tongs, binder clips, lime presses, and scissors; prying and unlatching with sudden elastic release; pressing springs and linkages; twisting threads, burrs, and spring keys; and compliant sliding under sustained normal force, from wiping surfaces to peeling and slicing.

Our ecosystem is built to generate physically faithful data with realistic force and tactile feedback across diverse dexterous-hand tasks [98, 99]. Opening a bottle illustrates why contact fidelity matters: for the same wrist motion, small shifts in finger placement or grip force determine whether the cap turns or the fingertips slip. Forge reproduces the contact forces and tactile cues needed to regulate each touch—from hooking a can tab to lifting a calendar page by its corner.

In Litchi’s *agentic* pipeline (Sec. 3), coding agents initialize friction and stiffness from published measurements, calibrate contact models in LitchiSim (Sec. 5.1) against real objects, and refine control programs [94] through simulated rollouts to harvest high-fidelity demonstration trajectories, with real-world trials guiding subsequent calibration.

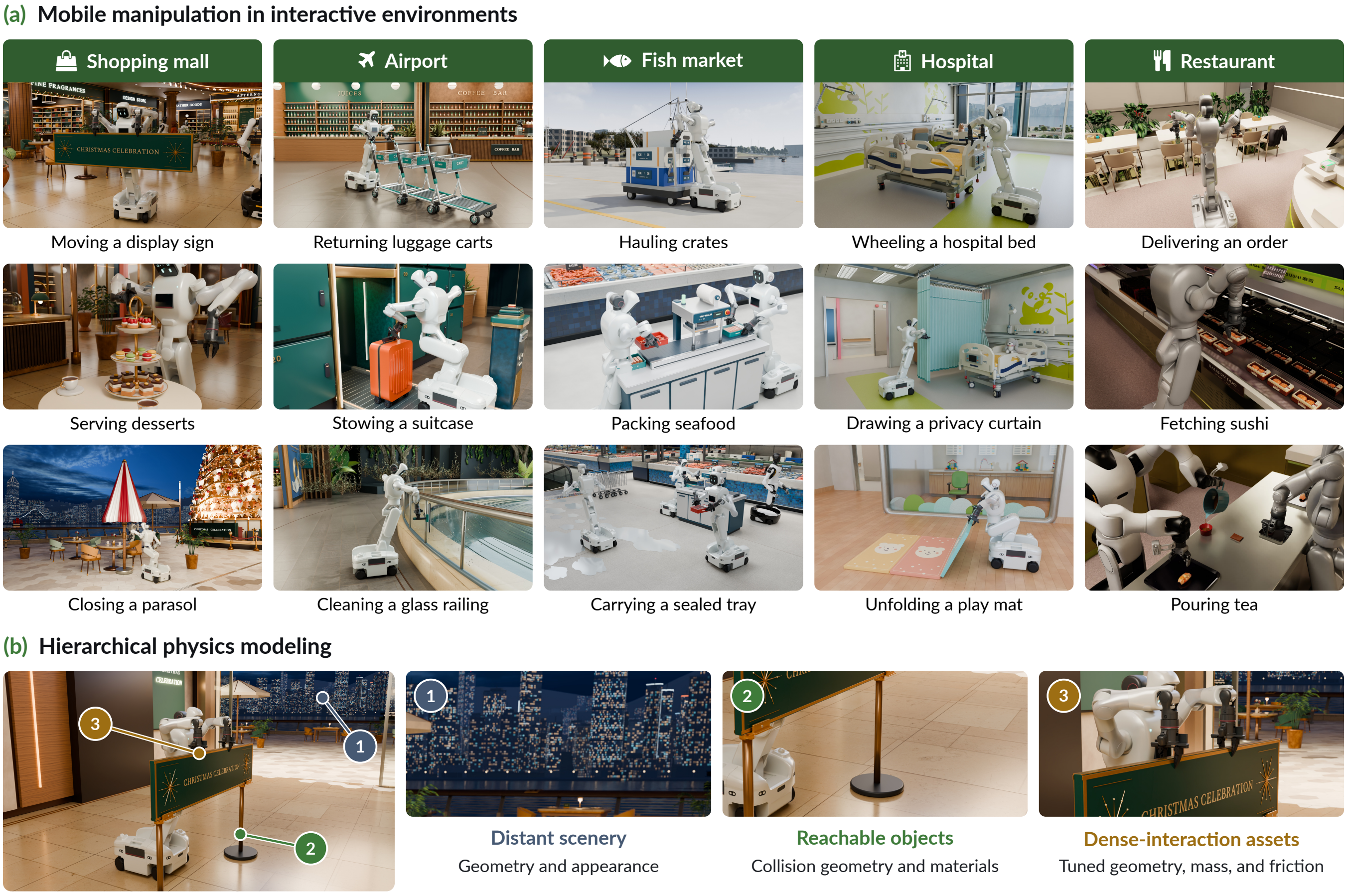

**Figure 8. Mobile manipulation in Litchi-Agora.** (a) Storyboard frames show 15 tasks across five environments. (b) In the mall scene, the skyline (1), the display stand (2), and the sign in the robot’s grasp (3) illustrate three tiers of physical fidelity.

### 5.3 Litchi-Agora: an interactive world beyond arm’s reach

Litchi-Agora offers interactive environments for mobile manipulation, spanning shopping malls, restaurants, hospitals, and airports. Many tasks in these environments extend beyond the reach of a stationary robot. A robot may transport supplies across a hospital ward, return luggage carts at an airport, or restock a market stall. In each case, the robot must position itself within reach of the object and then coordinate the motion of its base and arms to transport it through the environment.

Agora supports tasks in which *mobility and manipulation* are tightly coupled. A grasp that holds a cup steady as the robot lifts it from a counter may fail when the robot accelerates or turns. Conversely, the dimensions and orientation of a loaded cart constrain the paths a robot can take through a narrow aisle. Agora maintains the physical state of manipulated objects throughout the task, allowing the consequences of contact, motion, and changes in support to persist across successive actions.

Simulating mobile manipulation requires physical fidelity across a range of spatial scales, from the contact between a gripper and an object to the layout of an entire workspace. Agora addresses this through *hierarchical physics modeling* (Fig. 8b). Distant scenery captures the geometry and appearance of the environment beyond reach. Reachable objects have collision geometry and material properties, with mass and inertia specified for movable bodies. Dense-interaction assets are frequently manipulated objects whose contact geometry, mass distribution, and friction are tuned individually to model how they respond to grasping, sliding, and release.

### 5.4 Litchi-Pangea: a world large enough to get lost in

Spatial intelligence remains an open challenge for foundation models. Multimodal LLMs struggle to remember and recall the layout of a single video walkthrough [100]. In in-the-wild 360° visual search across transit hubs, retail spaces, and streets, top proprietary models find the target object or path only about 30% of the time [101]. V-IRL grounded agents in real street-level imagery [40], but it uses discrete views.

Pangea represents the world as a *continuous* spatial environment. It contains cities, campuses, stations, and shopping malls in which indoor and outdoor spaces connect seamlessly. Within this environment, embodied agents directly control their actions and movements, enabling continuous, human-like exploration of everyday places across settings and spatial scales.

The first version of Pangea is assembled in Blender [102]. At city scale the physics is deliberately light: collisions, kinematic locomotion, doors, and elevators. This leaves the budget for extent, visual fidelity, and long horizons. Supported tasks include visual search, instruction following, landmark-based localization, and spatial question answering requiring memory of entire trajectories.

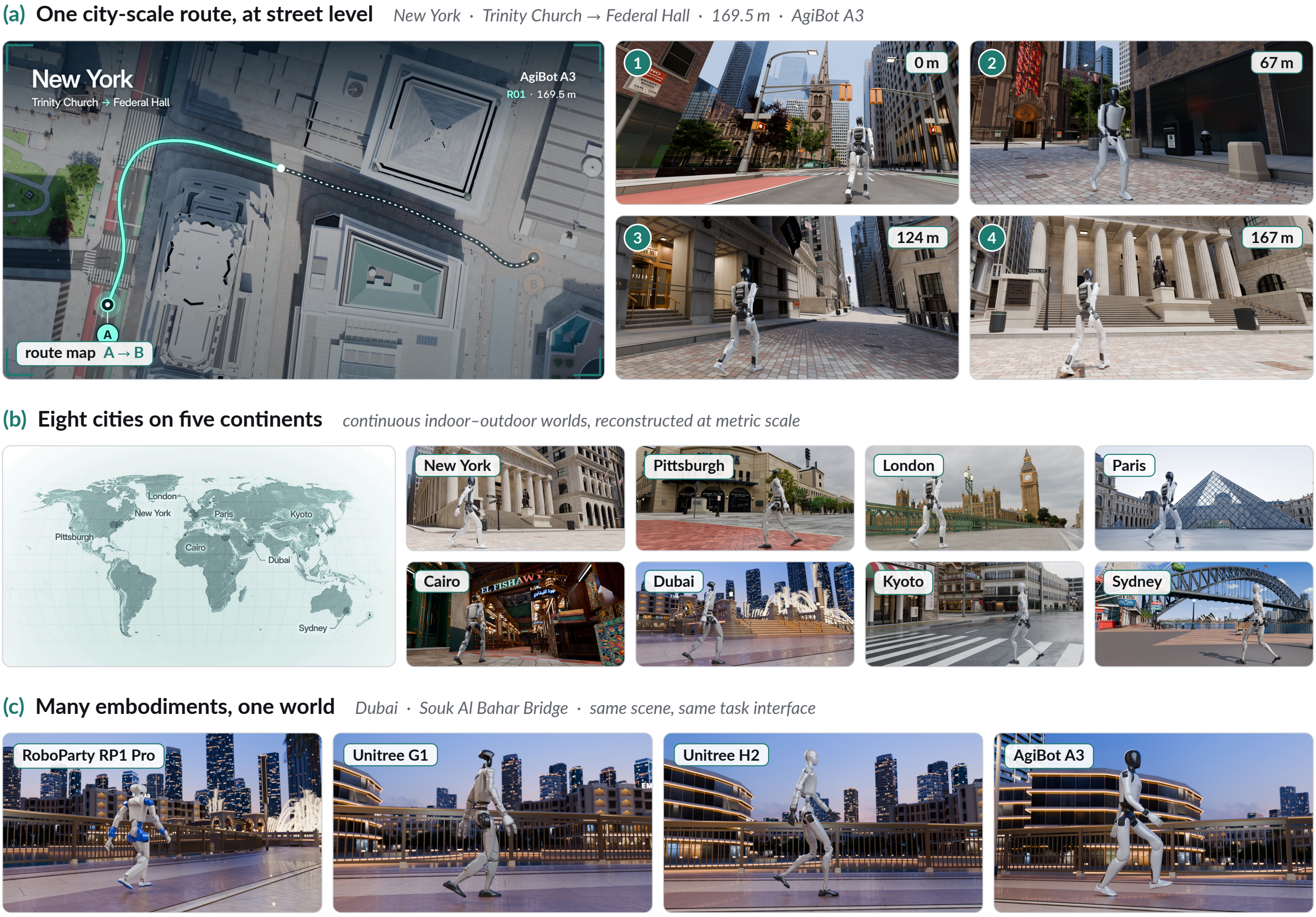

**Figure 9. Litchi-Pangea: city-scale worlds.** (a) One continuous route through lower Manhattan, from Trinity Church to Federal Hall (169.5 m), walked by an AgiBot A3: the route map and four street-level views at 0, 67, 124, and 167 m. (b) Pangea’s worlds currently span eight cities on five continents: New York, Pittsburgh, London, Paris, Cairo, Dubai, Kyoto, and Sydney. (c) One scene in Dubai hosts different embodiments—RoboParty RP1 Pro, Unitree G1, Unitree H2, and AgiBot A3—through the same task interface. All images are frames rendered from the corresponding 3D environments.

## 6 Early evidence

Litchi’s central bet is that agentic physics extension *compounds*. We report results from **LitchiCore**, the layer that carries this bet.

**Physics becomes reusable.** Of 75 tasks, 31 introduced at least one new solver; the other 44 needed no new solver. New solvers were needed in 17 of the first 25 tasks, 8 of the next 25, and 6 of the final 25 (Fig. 10a). The most reused mechanisms are bilinear cohesive damage, Hagen–Poiseuille tube resistance, and static beam response (6 tasks each). With the library, coding agents built an accepted simulation in 23.1% less time (30.6 versus 39.8 min; 18 paired trials on six tasks) [93].

**First real-world tests.** All solver components used below passed human verification. The real-world test is stricter and slower to scale, so we have run it on a first set of contact-rich tasks. Under matched conditions, with hardware trials held out from calibration and policy selection, policies developed in simulation succeeded in 30/30 trials of about 30 s of in-hand lemon rotation, 19/20 trials of cucumber peeling, and 8/10 trials of medicine-box barcode scanning (Fig. 10, bottom right). These results show the potential of zero-shot sim-to-real transfer; real-world testing will scale next.

## 7 What’s next? Grounding embodied intelligence in real life

Our goal is to ground embodied intelligence in real life—to complete, in one continuous episode, the tasks of human life at every physical scale. A robot crosses a city block, finds a fruit stall in a crowded market, buys lychees, carries them home, peels one without crushing it, and hands it to a person. We invite the community to scale Litchi with us along three axes (Fig. 10a–c)—physics, environments, and embodiments.

**Scaling physics.** Physics sets the ceiling of what a simulator can teach, so it is where we start. We will open-source the simulators in turn—Core first, then Forge, Agora, and Pangea—each *agent-buildable*, *measurement-grounded*, and *human-verified*. Bring us real tasks. Every task states the physical interactions it needs; human experts supply the physical sensing that agents lack, and each observation becomes a calibrated mechanism that passes human verification and joins the shared solver library, available to every level and every later task. We invite researchers to propose tasks, contribute data, and build benchmarks.

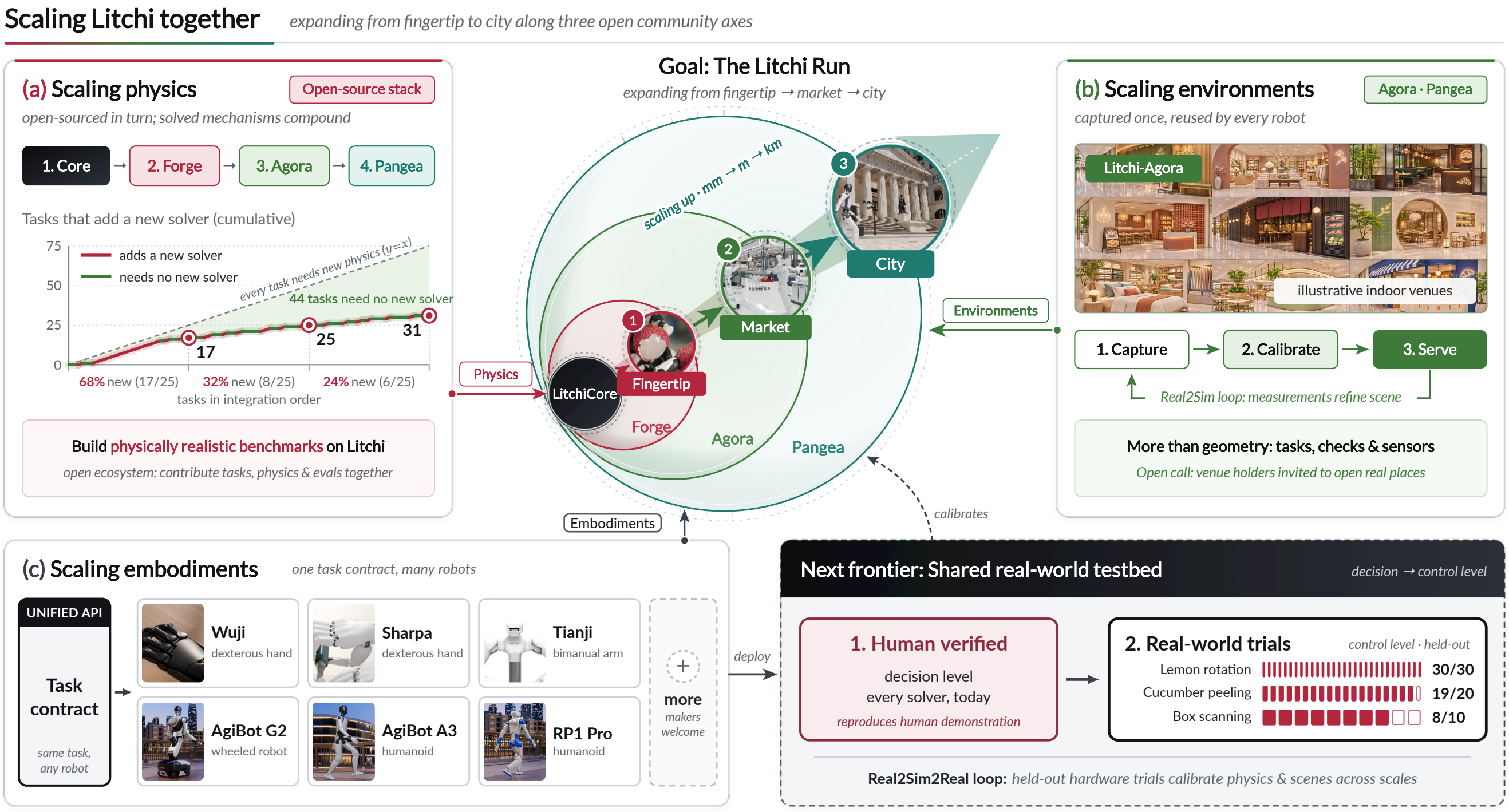

**Figure 10. Scaling Litchi together.** *Center:* the goal (*The Litchi Run*), expanding across physical scales from fingertip (**Litchi-Forge**) to market (**Litchi-Agora**) to city (**Litchi-Pangea**) on top of **LitchiCore**. Three open community axes feed into this hierarchy: (a) *Physics*: simulators are open-sourced in turn (Core → Forge → Agora → Pangea); the staircase counts, in integration order, the tasks that introduced at least one new solver (red) or needed none (green); the shaded gap to the dashed line $y = x$ counts the tasks that needed no new solver (44 of 75), and the share of each block of 25 tasks needing a new solver fell from 68% to 24% [93]. This forms an open ecosystem where the community can contribute physics and build physically realistic benchmarks on Litchi. (b) *Environments*: illustrative indoor venues in **Litchi-Agora**; each place is captured once, calibrated in a Real2Sim loop, and then serves every task and robot. (c) *Embodiments*: one unified task contract runs across diverse robots—including Wuji, Sharpa, Tianji, AgiBot G2 and A3, and RP1 Pro—with more makers welcome. *Bottom right:* the next frontier, a shared real-world testbed advancing verification from decision-level human verification to control-level hardware trials in a Real2Sim2Real calibration loop. The first such trials are shown: frozen policies developed in simulation, in held-out hardware trials, one cell per trial, filled if it succeeded.

**Scaling environments.** Real life is made of places, and a simulator is only as broad as the places it contains. We invite those who hold real environments to open them to simulation. An environment in Litchi is more than geometry: it comes with its tasks, success checks, sensors, and the physics they require. Each new environment compounds as each new mechanism does—captured once and calibrated by human experts (and, where available, against real-world tests), it then serves every task and every robot.

**Scaling embodiments.** A simulator is only as useful as the robots it can serve. The task contract (Eq. (1)) separates the task from the robot, and the platform already supports hands, arms, and humanoids from Sharpa, Wuji, Tianji, AgiBot, RoboParty, and Unitree, among others. We invite more robot makers to bring the embodiments that are actually useful. Real-world tests are the strictest check of a simulator and the hardest to scale; a shared testbed is how we intend to scale them, and they will be the main focus of our next phase.

# 8 Key takeaways

Building Litchi taught us as much about agents as about physics. We close with seven lessons, offered as an invitation.

- *Coding agents are not yet perfect judges of physics.* Left unconstrained, an agent takes shortcuts: it produces rollouts that look right and are physically wrong. It also rarely notices the detail that a person finds “obviously fake” at a glance—a peel that tears too cleanly, a cap that turns without resistance.
- *A domain expert and an agent together iterate fast.* Paired with a domain expert—a graphics researcher, or someone who understands the underlying mechanics—an agent turns an observation into a working solver design in a fraction of the usual time. The person supplies judgment and sensing; the agent provides the code and experiments.
- *Experience becomes harness.* The solvers, tests, and records from earlier tasks act as a harness that makes the agent better at physics it has not met before. Reuse is already measurable: over 75 tasks, the share needing a new solver fell from 68% to 24% (Fig. 10a).
- *Explicit mechanisms make human feedback accumulate.* In a generative simulator, physical knowledge is en-

coded implicitly in model parameters, so the error is hard to isolate and correct. In Litchi, a coding agent turns each piece of human feedback into an explicit revision of a physical model, a reusable solver, or a validation procedure. Once verified, the improvement joins the shared agentic harness and benefits every later task. Knowledge thus accumulates task by task instead of being relearned from scratch.

- *The community can build the physics library together.* We invite the community to co-build a task-oriented physics solver library (Fig. 10): bring the tasks you need, and help teach the mechanisms they require, much as judgments from many people train a reward model for a language model. Every contribution must pass decision-level human verification.
- *Policies developed in simulation can transfer zero-shot.* Early results are promising. Policies developed in Litchi and deployed on hardware succeeded in 30/30 trials of in-hand lemon rotation, 19/20 of cucumber peeling, and 8/10 of box scanning (Fig. 10, bottom right). Two choices mattered most. The first is to use each sensing modality well, so that vision, touch, and proprioception each carry the signal they measure best. The second is to randomize what calibration leaves uncertain (friction, mass, stiffness, sensor noise) or, as in box scanning, to act on measured feedback.
- *The real world is the next frontier.* Real deployment, starting with a shared testbed (Fig. 10, bottom right), will calibrate the physics through the stricter control-level test. A calibrated simulator then offers what hardware cannot: vastly more interaction, in effect an interpolation of the physical world between the points we have measured. Those interactions can train and evaluate S0, S1, and S2 models.

## 9 Conclusion

Each generation of simulators changed what robots could learn. The fourth changes who builds the simulator. Litchi pairs agentic construction with a principled allocation of physics across scales of space, time, and control: light where the world is large, strong where the hand meets it, and verified by people today and, increasingly, by the stricter test of the real world. In Feynman's spirit, an agent that can build the world it learns in can understand that world.

## References

[1] Emanuel Todorov, Tom Erez, and Yuval Tassa. MuJoCo: A Physics Engine for Model-Based Control. In *IEEE/RSJ IROS*, pages 5026–5033, 2012.

[2] Nathan Koenig and Andrew Howard. Design and Use Paradigms for Gazebo, an Open-Source Multi-Robot Simulator. In *IEEE/RSJ IROS*, 2004.

[3] Viktor Makoviychuk, Lukasz Wawrzyniak, Yunrong Guo, et al. Isaac Gym: High Performance GPU Based Physics Simulation for Robot Learning. In *NeurIPS Datasets and Benchmarks*, 2021.

[4] Jemin Hwangbo, Joonho Lee, Alexey Dosovitskiy, et al. Learning Agile and Dynamic Motor Skills for Legged Robots. *Science Robotics*, 4(26), 2019.

[5] OpenAI, Marcin Andrychowicz, Bowen Baker, et al. Learning Dexterous In-Hand Manipulation. *Int. J. Robot. Res.*, 39(1):3–20, 2020.

[6] Ankur Handa, Arthur Allshire, Viktor Makoviychuk, et al. DeXtreme: Transfer of Agile In-Hand Manipulation from Simulation to Reality. In *IEEE ICRA*, pages 5977–5984, 2023.

[7] Manolis Savva, Abhishek Kadian, Oleksandr Maksymets, et al. Habitat: A Platform for Embodied AI Research. In *IEEE/CVF ICCV*, 2019.

[8] Eric Kolve, Roozbeh Mottaghi, Winson Han, et al. AI2-THOR: An Interactive 3D Environment for Visual AI. *arXiv:1712.05474*, 2017.

[9] Chengshu Li, Ruohan Zhang, Josiah Wong, et al. BEHAVIOR-1K: A Benchmark for Embodied AI with 1,000 Everyday Activities and Realistic Simulation. In *CoRL*, 2022.

[10] Alexander Raistrick, Lahav Lipson, Zeyu Ma, et al. Infinite Photorealistic Worlds Using Procedural Generation. In *IEEE/CVF CVPR*, 2023.

[11] Yue Yang, Fan-Yun Sun, Luca Weihs, et al. Holodeck: Language Guided Generation of 3D Embodied AI Environments. In *IEEE/CVF CVPR*, 2024.

[12] Marcel Torne, Anthony Simeonov, Zechu Li, et al. Reconciling Reality through Simulation: A Real-to-Sim-to-Real Approach for Robust Manipulation. In *RSS*, 2024.

[13] NVIDIA. Cosmos World Foundation Model Platform for Physical AI. *arXiv:2501.03575*, 2025.

[14] Yecheng Jason Ma, William Liang, Guanzhi Wang, et al. Eureka: Human-Level Reward Design via Coding Large Language Models. In *ICLR*, 2024.

[15] Junyi Zhang, Wenli Xiao, Zihan Wang, et al. Cléo: From Robot-Use to Robot-Dev Agents. *arXiv:2612.07934*, 2026.

[16] Jiaheng Hu, Roberto Martín-Martín, Peter Stone, Rocky Duan, Zhenyu Jiang, and Guanya Shi. SimEX: Simulation-Integrated Robotics AutoResearch. *arXiv:2609.38982*, 2026.

[17] Wenli Xiao, Jia Xie, Tonghe Zhang, et al. ENPIRE: Agentic Robot Policy Self-Improvement in the Real World. In *CoRL*, 2026.

[18] Nadun Ranawaka, Josiah Wong, et al. SimFoundry: Modular and Automated Scene Generation for Policy Learning and Evaluation. *arXiv:2606.28276*, 2026.

[19] Yuanbo Lyu, Changjian Pan, Saining Zhang, et al. RFW-A: Agentic Procedural Generation of 400K Articulated Assets over 500 Categories. *arXiv:2610.40333*, 2026.

[20] Yichao Liang et al. EMPIRIC: Experiment-Driven Learning of Residual World Models for Robot Planning. *arXiv:2609.35047*, 2026.

[21] Ghadi Nehme et al. RoboBuilder: Agentic Robot Co-Design with Real-world Video Feedback in the Loop. *arXiv:2611.23855*, 2026.

[22] Heyang Yu, Haomin Li, Sihang Li, et al. RoboDoctor: Training-Free Recursive Self-Improvement for Robot Policies. *arXiv:2610.35604*, 2026.

[23] Carlos E. Jimenez, John Yang, Alexander Wettig, et al. SWE-bench: Can Language Models Resolve Real-World GitHub Issues? In *ICLR*, 2024.

[24] John Yang, Carlos E. Jimenez, Alexander Wettig, et al. SWE-agent: Agent-Computer Interfaces Enable Automated Software Engineering. In *NeurIPS*, 2024.

[25] Guanya Shi. From Sim2Real 1.0 to 4.0 for Humanoid Whole-Body Control and Loco-Manipulation. CVPR 2025 Workshop talk, 2025. Updated with agentic sim2real, Dec. 2026.

[26] Figure AI. Helix: A Vision-Language-Action Model for Generalist Humanoid Control. https://www.figure.ai/news/helix, 2025.

[27] Figure AI. Introducing Helix 02: Full-Body Autonomy. https://www.figure.ai/news/helix-02, 2026.

[28] NVIDIA, Johan Bjorck, et al. GR00T N1: An Open Foundation Model for Generalist Humanoid Robots. *arXiv:2503.14734*, 2025.

[29] Eric R. Kandel, James H. Schwartz, Thomas M. Jessell, Steven A. Siegelbaum, and A. J. Hudspeth. *Principles of Neural Science*. McGraw-Hill, 5th edition, 2013.

[30] J. Andrew Pruszynski and Stephen H. Scott. Optimal Feedback Control and the Long-Latency Stretch Response. *Experimental Brain Research*, 218(3):341–359, 2012.

[31] Russell Smith. Open Dynamics Engine. http://www.ode.org, 2001.

[32] Erwin Coumans and Yunfei Bai. PyBullet, a Python Module for Physics Simulation for Games, Robotics and Machine Learning. http://pybullet.org, 2016.

[33] Jeongseok Lee, Michael X. Grey, Sehoon Ha, et al. DART: Dynamic Animation and Robotics Toolkit. *Journal of Open Source Software*, 3(22):500, 2018.

[34] Russ Tedrake and the Drake Development Team. Drake: Model-Based Design and Verification for Robotics. https://drake.mit.edu, 2019.

[35] Alexey Dosovitskiy, German Ros, Felipe Codevilla, Antonio Lopez, and Vladlen Koltun. CARLA: An Open Urban Driving Simulator. In *CoRL*, 2017.

[36] Fanbo Xiang, Yuzhe Qin, Kaichun Mo, et al. SAPIEN: A SimulAted Part-Based Interactive ENvironment. In *IEEE/CVF CVPR*, pages 11094–11104, 2020.

[37] C. Daniel Freeman, Erik Frey, Anton Raichuk, Sertan Girgin, Igor Mordatch, and Olivier Bachem. Brax – A Differentiable Physics Engine for Large Scale Rigid Body Simulation. In *NeurIPS Datasets and Benchmarks*, 2021.

[38] Mayank Mittal, Pascal Roth, James Tigue, et al. Isaac Lab: A GPU-Accelerated Simulation Framework for Multi-Modal Robot Learning. *arXiv:2511.04831*, 2025.

[39] Yufei Wang, Zhou Xian, Feng Chen, et al. RoboGen: Towards Unleash-

ing Infinite Data for Automated Robot Learning via Generative Simulation. In *ICML*, 2024.

[40] Jihan Yang, Runyu Ding, Ellis Brown, Xiaojuan Qi, and Saining Xie. V-IRL: Grounding Virtual Intelligence in Real Life. In *ECCV*, 2024.

[41] Mengjiao Yang, Yilun Du, Kamyar Ghasemipour, Jonathan Tompson, Dale Schuurmans, and Pieter Abbeel. Learning Interactive Real-World Simulators. In *ICLR*, 2024.

[42] Tairan He, Jiawei Gao, Wenli Xiao, et al. ASAP: Aligning Simulation and Real-World Physics for Learning Agile Humanoid Whole-Body Skills. In *RSS*, 2025.

[43] The Newton Contributors. Newton: GPU-Accelerated Physics Simulation for Robotics and Simulation Research. Linux Foundation project, https://github.com/newton-physics/newton, 2026.

[44] Mayank Mittal, Calvin Yu, Qinxi Yu, et al. Orbit: A Unified Simulation Framework for Interactive Robot Learning Environments. *IEEE Robot. Autom. Lett.*, 8(6):3740–3747, 2023.

[45] Stone Tao, Fanbo Xiang, Arth Shukla, et al. Demonstrating GPU Parallelized Robot Simulation and Rendering for Generalizable Embodied AI with ManiSkill3. In *RSS*, 2025.

[46] Kevin Zakka, Baruch Tabanpour, Qiayuan Liao, et al. Demonstrating MuJoCo Playground. In *RSS*, 2025.

[47] Genesis Authors. Genesis: A Generative and Universal Physics Engine for Robotics and Beyond. https://github.com/Genesis-Embodied-AI/Genesis, 2024.

[48] Andrew Szot, Alex Clegg, Eric Undersander, et al. Habitat 2.0: Training Home Assistants to Rearrange their Habitat. In *NeurIPS*, 2021.

[49] Xavier Puig, Eric Undersander, Andrew Szot, et al. Habitat 3.0: A Co-Habitat for Humans, Avatars, and Robots. In *ICLR*, 2024.

[50] Chengshu Li, Fei Xia, Roberto Martín-Martín, et al. iGibson 2.0: Object-Centric Simulation for Robot Learning of Everyday Household Tasks. In *CoRL*, 2021.

[51] Angel Chang, Angela Dai, Thomas Funkhouser, et al. Matterport3D: Learning from RGB-D Data in Indoor Environments. In *3DV*, 2017.

[52] Kuan Zhang, Dongchen Liu, Qiyue Zhao, et al. Towards Generalist Game Agents: A Survey of Foundation Models in Virtual Worlds. *Transactions on Machine Learning Research*, 2026.

[53] Josh Tobin, Rachel Fong, Alex Ray, Jonas Schneider, Wojciech Zaremba, and Pieter Abbeel. Domain Randomization for Transferring Deep Neural Networks from Simulation to the Real World. In *IEEE/RSJ IROS*, pages 23–30, 2017.

[54] Ashish Kumar, Zipeng Fu, Deepak Pathak, and Jitendra Malik. RMA: Rapid Motor Adaptation for Legged Robots. In *RSS*, 2021.

[55] Zizhuo Wang, Ming-Ju Lee, Shaoting Zhu, Haozhe Lou, Hang Zhao, and Yiming Li. TactileStep: Sole Tactile Learning for Regulating Foot-Terrain Interaction in Humanoid Locomotion. In *CoRL*, 2026.

[56] Ming-Ju Lee, Zizhuo Wang, Shaoting Zhu, Haozhe Lou, Hang Zhao, and Yiming Li. Echo in the Steps: Learning Perceptive Humanoid Parkour with Gated Memory. In *CoRL*, 2026.

[57] Zoey Chen, Aaron Walsman, Marius Memmel, et al. URDFormer: A Pipeline for Constructing Articulated Simulation Environments from Real-World Images. In *RSS*, 2024.

[58] Xinhao Liu, Jiaqi Li, Youming Deng, et al. Wanderland: Geometrically Grounded Simulation for Open-World Embodied AI. In *IEEE/CVF CVPR*, 2026.

[59] Xiangyu Han, Mengyu Yang, Jiaqi Li, et al. WildCity: A Real-World City-Scale Testbed for Rendering, Simulation, and Spatial Intelligence. In *ECCV*, 2026.

[60] Nikhil Sobanbabu, Guanqi He, Tairan He, Yuxiang Yang, and Guanya Shi. Sampling-Based System Identification with Active Exploration for Legged Robot Sim2Real Learning. In *CoRL*, 2025.

[61] Marius Memmel, Andrew Wagenmaker, Chuning Zhu, Dieter Fox, and Abhishek Gupta. ASID: Active Exploration for System Identification in Robotic Manipulation. In *ICLR*, 2024.

[62] Alexander Raistrick, Lingjie Mei, Karhan Kayan, et al. Infinigen Indoors: Photorealistic Indoor Scenes using Procedural Generation. In *IEEE/CVF CVPR*, 2024.

[63] Lirui Wang, Yiyang Ling, Zhecheng Yuan, et al. GenSim: Generating Robotic Simulation Tasks via Large Language Models. In *ICLR*, 2024.

[64] Soroush Nasiriany, Abhiram Maddukuri, Lance Zhang, et al. RoboCasa: Large-Scale Simulation of Everyday Tasks for Generalist Robots. In *RSS*, 2024.

[65] Jake Bruce, Michael Dennis, Ashley Edwards, et al. Genie: Generative Interactive Environments. In *ICML*, 2024.

[66] Tianyu Xin, Wanqi Zhong, Bowen Hu, et al. PrismWAM: Decoupling State Representations in World Action Models. *arXiv:2610.26564*, 2026.

[67] Paul F. Christiano, Jan Leike, Tom B. Brown, Miljan Martic, Shane Legg, and Dario Amodei. Deep Reinforcement Learning from Human Preferences. In *NeurIPS*, 2017.

[68] Long Ouyang, Jeffrey Wu, Xu Jiang, et al. Training Language Models to Follow Instructions with Human Feedback. In *NeurIPS*, 2022.

[69] Jingbo Wang. Robot Simulation RSI. Lecture slides, NVIDIA GEAR Lab, https://wangjingbo1219.github.io/robot_simulation_rsi_lecture/slides.pdf, 2026.

[70] Chonghan Qin, Dongming Wu, Kaituo Feng, et al. Towards Agentic Robots: Model, Data, Environment, and Harness. *arXiv:2610.20442*, 2026.

[71] Pu Hua et al. GenSim2: Scaling Robot Data Generation with Multi-modal and Reasoning LLMs. In *CoRL*, 2024.

[72] Maxence Faldor et al. OMNI-EPIC: Open-endedness via Models of Human Notions of Interestingness with Environments Programmed in Code. In *ICLR*, 2025.

[73] William Liang et al. Eurekaverse: Environment Curriculum Generation via Large Language Models. In *CoRL*, 2024.

[74] Narayanan Palghat Parameswaran et al. FCTS: Failure-Guided Curriculum Tree Search over Generated Terrain for Legged Parkour. *arXiv:2610.22619*, 2026.

[75] Long Le et al. Articulate-Anything: Automatic Modeling of Articulated Objects via a Vision-Language Foundation Model. In *ICLR*, 2025.

[76] Wenbo Wang, Fangyun Wei, Chang Xu, and Baining Guo. TwinScaler: Scaling Up Real-world Robot Demonstrations via Automated Digital Twin Reconstruction, Identification, and Simulation. *arXiv:2611.41005*, 2026.

[77] Jinzhong Gu et al. Real2Worlds2Real: Scaling Self-Improving Agentic Real2Sim2Real for Robot Manipulation. *arXiv:2611.31098*, 2026.

[78] Bowei Li, Yuner Zhang, and Changliu Liu. ARSTAG: An Agentic Real2Sim2Real System for Task-Specific Robot Data Generation. *arXiv:2609.24563*, 2026.

[79] Filip Bjelonic, Fabian Tischhauser, and Marco Hutter. Towards Bridging the Gap: Systematic Sim-to-Real Transfer for Diverse Legged Robots. *Int. J. Robot. Res.*, 2026.

[80] Nolan Fey et al. Contact-UAN: Unsupervised Actuator Networks as a Residual World Model for Humanoid Control. In *CoRL*, 2026.

[81] Peilin Wu et al. LoopSR: Looping Sim-and-Real for Lifelong Policy Adaptation of Legged Robots. In *IEEE/RSJ IROS*, 2025.

[82] Yuxuan Wang et al. From Experts to a Generalist: Toward General Whole-Body Control for Humanoid Robots. In *NeurIPS*, 2025.

[83] Jie Xu et al. Neural Robot Dynamics. In *CoRL*, 2025.

[84] Qiayuan Liao et al. SuperMimic: Scaling Humanoid Whole-Body Control with One Differentiable World Model. In *CoRL*, 2026.

[85] Chao Chen et al. HumanoidNDM: Closing the Training-Deployment Gap of Motion Tracking via Humanoid Neural Dynamics Model. In *CoRL*, 2026.

[86] Dongwon Son et al. PaletteSim: Fast Multi-Engine Neural Simulation. *arXiv:2611.38697*, 2026.

[87] Zechu Li, Yufeng Jin, Xiaoyang Liu, et al. HARBOR: A Harness Framework for Agentic Robot Reinforcement Learning. *arXiv:2606.08610*, 2026.

[88] Zhuoyuan Yu, Jiacheng Wang, Tianle Liu, et al. F4R: Failure-Driven Recognition, Reconstruction, Refinement, and Redeployment for Continual Robot Self-Improvement. *arXiv:2609.35575*, 2026.

[89] Tianjiao Yu, Zhilin Ou, Yifan Shen, et al. CoDA: Co-Evolution of Data Engines and Action Policies. *arXiv:2610.22362*, 2026.

[90] Yanjiang Guo et al. VLAW: Iterative Co-Improvement of Vision-Language-Action Policy and World Model. *arXiv:2602.12063*, 2026.

[91] Jingbo Wang. What Stops Recursive Self-Improvement in Robotics? Lessons from 123 Rounds of Agentic Skill Discovery. *arXiv:2609.31760*, 2026.

[92] Xuanlin Li et al. Evaluating Real-World Robot Manipulation Policies in Simulation. In *CoRL*, 2024.

[93] Jiankun Zhong, Kexu Li, Tianyu Xin, Wanqi Zhong, Jiakang Jin, Fanghao Li, Chuyang Ye, Zhuoran Li, Chenfeng Fu, Haoxi Ran, et al. LitchiCore: A Task-Oriented Physics Engine for Real-to-Sim-to-Real Robot Learning. *arXiv preprint arXiv:2612.40699*, 2026.

[94] Jacky Liang, Wenlong Huang, Fei Xia, et al. Code as Policies: Language Model Programs for Embodied Control. In *IEEE ICRA*, pages 9493–9500, 2023.

[95] Daniel Kahneman. *Thinking, Fast and Slow*. Farrar, Straus and Giroux, 2011.

[96] Miles Macklin. Warp: A High-Performance Python Framework for GPU Simulation and Graphics. NVIDIA GPU Technology Conference, 2022.

[97] Haozhe Lou, Runyi Yang, Wanqi Zhong, et al. DexNinja: Learning Robust Dexterous Cutting Policy with a Real-to-Sim-to-Real Data Engine. In *CoRL*, 2026.

[98] Anas Houssaini, François Hogan, Kenneth Shaw, et al. Dex-S0: A Hand-Object Interaction Controller to Map Coarse Behaviors into Fine-Grained Actions. *arXiv:2611.38281*, 2026.

[99] Kushal Kedia, Tyler Ga Wei Lum, Jeannette Bohg, and Karen Liu. SimToolReal: An Object-Centric Policy for Zero-Shot Dexterous Tool Manipulation. In *RSS*, 2026.

[100] Jihan Yang, Shusheng Yang, Anjali W. Gupta, Rilyn Han, Li Fei-Fei, and Saining Xie. Thinking in Space: How Multimodal Large Language Models See, Remember, and Recall Spaces. In *IEEE/CVF CVPR*, 2025.

[101] Heyang Yu, Yinan Han, Xiangyu Zhang, Baiqiao Yin, Bowen Chang, Xiangyu Han, Xinhao Liu, Jing Zhang, Marco Pavone, Chen Feng, Saining Xie, and Yiming Li. Thinking in 360°: Humanoid Visual Search in the Wild. In *IEEE/CVF CVPR*, 2026.

[102] Blender Online Community. Blender. https://www.blender.org, 2026.